\ifdefined\pdfminorversion\pdfminorversion=7\fi
\documentclass[sigconf,nonacm,screen,10pt]{acmart}

\setcopyright{none}
\hypersetup{keeppdfinfo}
\makeatletter
\renewcommand{\@titlefont}{\sffamily\bfseries\fontsize{14pt}{17pt}\selectfont}
\renewcommand{\@subsecfont}{\bfseries\large\section@raggedright}
\makeatother
\usepackage{colortbl}
\usepackage{tabularx}

\newcolumntype{L}{>{\raggedright\arraybackslash}X}
\newcommand{\oursrow}{\rowcolor[gray]{0.94}}

\newcommand{\method}{\textsc{SR-Cert}}
\newcommand{\rcert}{\textsc{R-cert}}

\definecolor{linkblue}{HTML}{185487}
\fancypagestyle{preprint}{
  \fancyhf{}
  \fancyhead[L]{\normalsize LLMs Propose, Data Decide}
  \fancyhead[R]{\normalsize\method{}}
  \fancyfoot[C]{\normalsize\thepage}
  \renewcommand{\headrulewidth}{0pt}
}

\begin{document}
\hypersetup{allcolors=linkblue}
\fancypagestyle{firstpagestyle}{
  \fancyhf{}
  \fancyfoot[L]{\small Code: \url{https://github.com/ZDB932-ai/SR-Cert}}
  \fancyfoot[C]{\normalsize\thepage}
  \renewcommand{\headrulewidth}{0pt}
}
\raggedbottom
\title[LLMs Propose, Data Decide]{LLMs Propose, Data Decide: \texorpdfstring{\\}{}Separating Language-Guided Proposal from \texorpdfstring{\\}{}Data-Grounded Verification in Equation Discovery}
\newcommand{\affnum}[1]{\texorpdfstring{\textsuperscript{#1}}{}}
\newcommand{\affrole}[2]{\affnum{#1,\ensuremath{#2}}}
\author{Debang Zhang\affrole{1}{\ast}}
\author{Haoyang Yu\affrole{1}{\ast}}
\author{Hanyuhe Zhang\affnum{2}}
\author{Cheng Liu\affnum{1}}
\author{Haozhe Jia\affnum{1}}
\author{Lei Wang\affnum{3}}
\author{Wenshuo Chen\affrole{4}{\dagger}}
\makeatletter
\renewcommand{\@mkauthors@iii}{%
  \global\setbox\mktitle@bx=\vbox{%
    \unvbox\mktitle@bx
    \centering
    {\normalsize\sffamily\renewcommand{\and}{\hspace{0.6em}}\authors\par}
    \smallskip
    \normalsize
    \affnum{1}Shandong University, China\quad
    \affnum{2}Sichuan University, China\quad
    \affnum{3}Griffith University, Australia\\
    \affnum{4}The Hong Kong University of Science and Technology, China\par
    {\small \affnum{\ensuremath{\ast}}Equal contribution (co-first authors).\qquad
    \affnum{\ensuremath{\dagger}}Corresponding author.\par}}}
\makeatother
\begin{abstract}
Large language models (LLMs) are increasingly used in symbolic regression to propose equations from scientific text and observations.
Nevertheless, proposing and fitting candidates is only half the task: a system must also decide when the data justify accepting an equation and ending the search.
Existing systems rely on either global average-error thresholds, which ignore how error tolerances vary across equations and observations, or LLM self-judgment, which varies across models and can accept wrong equations.
We introduce \method{}, a framework separating language-guided proposal from numerical verification.
An LLM proposer suggests candidate structures, a numerical solver fits equations, and a text-free verifier (\rcert{}) governs stopping and acceptance.
Specifically, \rcert{} checks every observation with a Pointwise Error Model, removes redundant terms and checks candidate agreement on new inputs, and tests a single locked equation on held-out data.
On LLM-SRBench under shared limits, \method{} surpasses SRHarness by 9.2--16.7 percentage points in symbolic accuracy across two LLMs, using only 4.4--6.8\% as many recorded tokens and achieving 95.3\% precision on accepted equations.
Ablations show that task descriptions, joint term search and pointwise tolerances raise recovery, while candidate agreement makes acceptance reliable.
When integrated into existing symbolic regression agents, \mbox{\textsc{R-Cert}} improves symbolic accuracy and reduces recorded token consumption in most agent--model pairs.
\end{abstract}

\keywords{symbolic regression, numerical verification, scientific discovery, language agents, selective prediction}
\begin{teaserfigure}
  \centering
  \captionsetup{belowskip=0pt}
  \includegraphics[width=\textwidth]{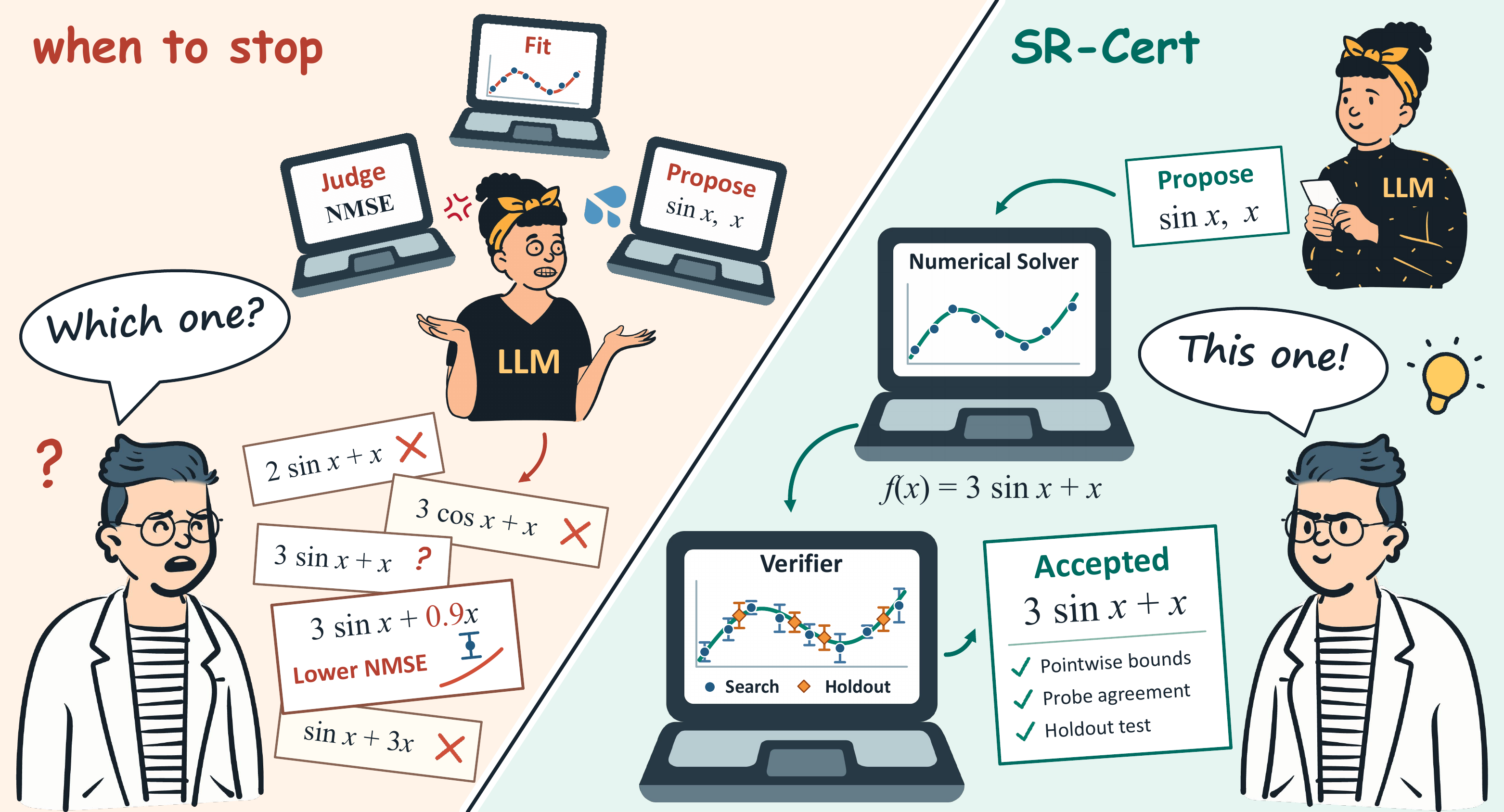}
  \caption{How \method{} proposes and verifies equations when the lowest-error fit has the wrong coefficient.}
  \Description{On the left, the equation with coefficient 0.9 on x has lower error. On the right, an LLM proposes sine of x and x, a solver fits the coefficients, and the verifier accepts three times sine of x plus x after three numerical checks.}
  \label{fig:overview}
\end{teaserfigure}
\balance
\maketitle
\clearpage
\nobalance
\pagestyle{preprint}

\setlength{\parskip}{2pt plus 0.5pt minus 0.5pt}
\setlength{\leftmargini}{1.35em}
\section{Introduction}
\label{sec:intro}

Automated scientific discovery is advancing rapidly as artificial intelligence takes a larger role in analyzing experimental and simulated data.
As a central branch of this effort, symbolic regression seeks to uncover concise, interpretable mathematical equations directly from observed data.
Recently, large language models (LLMs) have brought major gains to symbolic regression by using scientific knowledge to guide the search.
Existing LLM-based methods follow two main designs: \emph{LLM-propose systems}, where an LLM suggests equation structures or terms for numerical routines to fit and rank, and \emph{agentic frameworks}, where an LLM writes analysis code, inspects residuals, and drives multi-turn search.
Both designs strengthen candidate generation beyond classical symbolic regression~\citep{cranmer2023pysr}, but both leave a core bottleneck unresolved: generating and fitting equations is only half of the task.
\emph{When do the observed data actually justify accepting an equation and ending the search?}

\begin{figure*}[t]
  \centering
  \includegraphics[width=\textwidth]{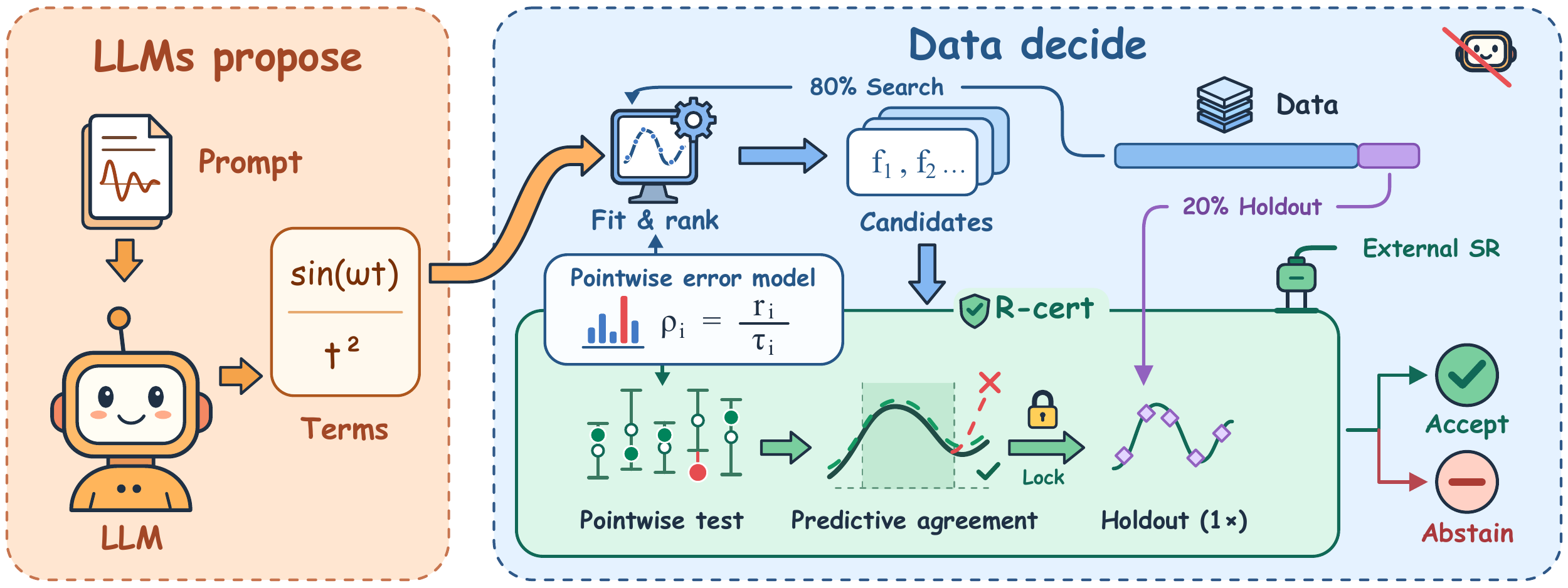}
  \Description{A pipeline diagram separates language-guided proposal from numerical fitting and pointwise verification. The verifier checks candidate agreement and a locked holdout before accepting or abstaining.}
  \caption{\textbf{The \method{} framework.} Only the LLM proposer reads the task description. The numerical solver assembles candidate equations, and \rcert{} applies three text-free checks (pointwise tolerance $\rho_J\le 1$, predictive agreement across survivors, and a single holdout test $\rho_H\le 1$) to accept or abstain. External SR agents can also call \rcert{}, which makes no LLM calls.}
  \label{fig:framework}
\end{figure*}

LLM-propose systems such as LLM-SR~\citep{shojaee2024llmsr}, LaSR~\citep{grayeli2024lasr}, IGSR~\citep{saveliev2026igsr}, and LLM-PySR~\citep{xie2026llmpysr} use scientific descriptions to suggest promising equation structures.
However, they still rely on global average errors such as MSE or NMSE to rank candidates or stop early, which leads to two key limitations.
First, an average error treats all observations equally, even though rounding errors vary sharply across data points.
As a result, a global metric can reject a true equation at sensitive points while favoring a wrong one with a lower average error.
In particular, even a small residual can exceed the rounding tolerance on a precisely recorded observation (\S\ref{sec:error_model}).
Second, fitting the observed data closely does not mean the equation is unique: two different equations can match on the given dataset but give very different predictions on new inputs.
Because ranking always returns a top candidate, wrong or non-unique equations can be returned without warning.

In contrast, agentic frameworks such as SR-Scientist~\citep{xia2025srscientist} and SRHarness~\citep{yu2026srharness} let the LLM run code, inspect residuals, and iterate across turns.
Diagnostic tools help an agent see \emph{how} to revise an equation, not \emph{whether} the data already settle it.
Putting proposal, evaluation, and stopping inside one LLM loop causes two failures.
Without an objective stopping rule, agents keep searching long after finding a correct equation, spending hundreds of thousands of tokens per task, returning wrong equations on weaker backbones, and even overwriting earlier correct discoveries on subsequent rounds (\S\ref{sec:exp_verifier}, Appendix~\ref{app:time_controls}).
Asking an LLM judge to decide acceptance gives model-dependent results~\citep{huang2024large}: ranking candidates is not the same as judging validity. Judges that all rank the right equation first can still disagree on whether to accept it, and several accept wrong equations when no candidate is correct (\S\ref{sec:language}).
Taken together, both lines of work point to a clear principle: \textbf{LLMs should propose candidates, and the data should decide when to accept one.}

Based on this principle, we introduce \textbf{\method{}} (Figures~\ref{fig:overview} and~\ref{fig:framework}), a framework that cleanly separates language-guided proposal from data-grounded verification.
Specifically, the \emph{LLM proposer} uses task descriptions to suggest candidate structures, while a \emph{numerical solver} assembles and fits equations.
All stopping and acceptance decisions belong solely to a text-free \emph{numerical verifier} (\rcert{}).
It checks every observation with our Pointwise Error Model, drops equations with unnecessary extra terms, and verifies that all remaining candidates agree on new inputs before running a single holdout test.

By grounding stopping and acceptance in the Pointwise Error Model and candidate agreement rather than global average errors or LLM self-judgment, \method{} reduces both over-searching and wrong acceptances.
Crucially, because \rcert{} reads no text and spends zero LLM tokens, its decisions on a fixed candidate pool do not depend on prompt wording, and the same verifier can run inside existing discovery agents.

Our main contributions are summarized as follows:
\begin{itemize}
  \item \textbf{Decoupled framework (\S\ref{sec:method}).} We introduce \method{}, separating an LLM proposer and numerical solver from a text-free verifier (\rcert{}) that can also run inside external agents.
  \item \textbf{Pointwise verification and agreement (\S\ref{sec:error_model}--\ref{sec:minimality}, \S\ref{sec:error_evidence}--\ref{sec:competition}).} We combine a Pointwise Error Model with redundant-term pruning and candidate agreement on new inputs to catch wrong equations that still pass a holdout.
  \item \textbf{Ranking vs.\ acceptance in LLM judges (\S\ref{sec:language}).} We show that judges that rank equations equally well can still disagree on which to accept, and some accept wrong equations when no candidate is correct. \rcert{} replaces this judgment with a numerical rule that needs no LLM calls.
  \item \textbf{End-to-end evaluation (\S\ref{sec:exp_end_to_end}, \S\ref{sec:ablations}).} Under shared limits on LLM-SRBench, \method{} surpasses SRHarness by 9.2--16.7 percentage points in symbolic accuracy using 4.4--6.8\% as many recorded tokens, and its acceptances are 95.3\% precise.
\end{itemize}

\section{Related Work}
\label{sec:related}

\paragraph{Classical symbolic regression.}
Early work searched experimental data for conserved quantities~\citep{schmidt2009distilling}. SINDy selects a sparse set of terms from a library~\citep{brunton2016discovering}, AI Feynman exploits symmetries and separability~\citep{udrescu2020aifeynman}, and PySR trades fit against complexity in evolutionary search~\citep{cranmer2023pysr}. Scientific benchmarks test whether these searches recover the generating equation~\citep{matsubara2024srsd,kahlmeyer2026erbench}.

Accurate predictions can coexist with uncertainty about the equation. Noise can obscure its structure~\citep{fajardo2023limits}, and even a noiseless trajectory may leave the parameters of a linear system undetermined~\citep{stanhope2014identifiability}.
Bounded-error estimation identifies parameters consistent with observation tolerances~\citep{jaulin1993set}. Recent work measures sensitivity to rounding~\citep{yu2026eic}, localizes fitting errors~\citep{li2026postdiag}, or estimates extrapolation uncertainty from candidate disagreement~\citep{cham2026structural}.
Active methods use disagreement to choose the next measurement~\citep{bongard2007automated,medina2023active}. With fixed data, \rcert{} instead withholds acceptance when the surviving fits disagree on unlabeled inputs.

\paragraph{LLM-based symbolic regression.}
In \emph{LLM-propose} systems, language models suggest structures for numerical fitting~\citep{shojaee2024llmsr,grayeli2024lasr,ma2024sga}. Variable names and descriptions can guide this search~\citep{ma2026variable,yu2026srharness}. IGSR provides feedback on individual terms~\citep{saveliev2026igsr}, and LLM-PySR uses numerical rules to retain candidates and stop search~\citep{xie2026llmpysr}. FunctionEvolve shows how collinear inputs make materials equations in LLM-SRBench ambiguous~\citep{xia2026functionevolve}. In \emph{agentic} systems, the LLM can also write code, inspect residuals and plan experiments~\citep{xia2025srscientist,yu2026srharness,llmidea}.

LLMs can struggle to correct their own reasoning~\citep{huang2024large}, and context can affect their judgments~\citep{xu-etal-2025-context}. Even a model that can rank answers may struggle to reject all options when none is correct~\citep{tam2025none,kim-jung-2026-penalty}. Following work on selective prediction~\citep{geifman2019selectivenet,kamath2020selective}, we evaluate acceptance separately from equation recovery. In \method{}, the LLM proposes terms and \rcert{} decides when to stop and whether to accept.

\section{The \method{} Framework}
\label{sec:method}

An equation can rank first even when every candidate is wrong. Given observations $\mathcal{D}=\{(x_i,y_i)\}_{i=1}^N$, \method{} returns its best available equation $\hat f$ together with a decision to accept or abstain.

In Figure~\ref{fig:framework}, only the LLM proposer reads the description. The solver combines terms and fits coefficients. The verifier, \rcert{}, asks two questions. Does each prediction fall within the error allowed by rounding and noise? Do the equations that pass still agree on new inputs? Once the candidate pool and numerical inputs are fixed, the verdict is independent of wording.

We reserve 20\% of the observations as a holdout set $H$. From the remaining fitting and validation data we sample up to 4,000 observations without replacement to form $J$. Reusing $J$ gives successive fits the same tests, but also lets these tests shape later proposals. Only $H$ remains unseen throughout search.

\subsection{From language to fitted equations}
\label{sec:llm_tool}

\paragraph{Proposing terms.}
The solver first searches a library of common terms. In each round the LLM sees the optional description, variable ranges, terms already tried, the current equation and its residual diagnostics. It can add terms or suggest reversible transformations of the target. For example, a description of periodic forcing may suggest $\sin(\omega t)$. The solver estimates $\omega$ and tests combinations that include or omit this term.

\paragraph{Combining terms.}
For each transformation $\mathcal T$ of the target, including the identity, the solver fits
\begin{equation}
  \mathcal T(y,x)=c_0+\sum_{j\in B} c_j\,\phi_j(x;\theta_j),
  \label{eq:sr_assembly}
\end{equation}
where $B$ selects built-in and proposed terms, $c_j$ are coefficients and $\theta_j$ are nonlinear parameters. A term that explains little alone may help in combination. Beam search therefore retains several subsets at each step, reserving space for both library and proposed terms. The solver also explores smaller subsets by backward elimination. It inverts $\mathcal T$ to obtain an equation $f$ for $y$ and retains promising fits by validation error in $y$.

\subsection{Pointwise Error Model}
\label{sec:error_model}

\paragraph{How much error can rounding explain?}
The absolute residual at observation $i$ is $r_i(f)=|f(x_i)-y_i|$. Normalized mean squared error (NMSE) divides the mean of $r_i(f)^2$ by the target variance. A small global average can hide large errors on precisely recorded observations. For each fitted equation $f$ and observation $i$, we compute a pointwise tolerance
\begin{equation}
  \tau_i(f)=b_i+I_i(f)+E_i(f).
  \label{eq:tau}
\end{equation}
Here $b_i$ covers target rounding and declared noise. For the full equation, including any inverse transformation, $I_i(f)$ accounts for the effect of input rounding and noise~\citep{higham2002accuracy}, and $E_i(f)$ for roundoff during evaluation~\citep{solovyev2018roundoff}.

\paragraph{Why the equation matters.}
A change of size $\Delta x$ in the input changes $f(x)=x$ by $\Delta x$. For $f(x)=1/x$, the change is about $\Delta x/x^2$ when $\Delta x$ is small relative to $|x|$. A single tolerance large enough for the reciprocal near zero could admit errors far beyond what rounding explains elsewhere.

Let $\Delta x_{ik}$ bound the error in coordinate $x_{ik}$ and $\mathcal X_i$ denote the resulting box around $x_i$. For smooth $f$, the change in its value anywhere in $\mathcal X_i$ is bounded by
\begin{equation}
 \sum_k \Delta x_{ik}\left(|\partial_k f(x_i)| + d_{ik}\right),
 \label{eq:sensitivity}
\end{equation}
where $d_{ik}$ bounds the deviation of $\partial_k f$ from its value at $x_i$ throughout $\mathcal X_i$. This follows by integrating the gradient along the line to the perturbed input. For additive fits, we sum signed derivatives before taking absolute values to preserve cancellation. We bound the remaining variation term by term. Appendix~\ref{app:sr_numerics} gives the interval calculation we use when derivatives are unsuitable.

\paragraph{Checking each observation.}
If the true equation holds for the unrounded data and the tolerances cover all three error sources, the triangle inequality gives $r_i(f)\leq\tau_i(f)$. The error ratio $\rho_i$ divides each residual by its tolerance, and $\rho_S$ is the maximum error ratio over a set of observations $S$,
\begin{equation}
  \rho_i(f)=\frac{r_i(f)}{\tau_i(f)},\qquad
  \rho_S(f)=\max_{i\in S}\rho_i(f).
  \label{eq:rho}
\end{equation}
A fit passes the residual check if $\rho_J(f)\leq1$. One violation suffices to reject the fitted equation under the stated error model, since accurate predictions elsewhere cannot explain that discrepancy. We also require finite predictions and tolerances. Median relative uncertainty must stay below one for each fitted term. For a fixed expression, we apply this condition to the expression as a whole.

\paragraph{Fitting with the same tolerances.}
For additive equations, we start with ordinary least squares. Weighted least squares then minimizes the sum of squared error ratios on $J$. Weighted minimax fitting targets the worst observation by finding the smallest $\lambda$ such that
\[
  r_i(f)\le \lambda\,\tau_i \quad \text{for every } i\in J.
\]
Changing the coefficients also changes the sensitivity of the prediction. We therefore hold $\tau_i$ fixed within a step, recompute it after each update and retain the fit with the smallest $\rho_J$. If search continues, we show the LLM up to five observations with the largest error ratios so it can propose terms that explain those errors.

\subsection{Agreement among compatible equations}
\label{sec:minimality}

Even a perfect fit can be ambiguous. If $y=x_2=x_1^2$ throughout the data, both $y=x_2$ and $y=x_1^2$ have zero residual on $J$ and $H$. Tightening the tolerance cannot distinguish them. At $(x_1,x_2)=(2,5)$ they predict 5 and 4. The input alone reveals disagreement. A measurement there could settle the choice.

\paragraph{Removing redundant terms.}
If a candidate using $x$ and $\sin x$ already explains every observation, adding $x^2$ may alter extrapolations without explaining any new data point. Let $\mathcal B(f)$ be the terms in Eq.~\ref{eq:sr_assembly}, including the constant if $c_0\ne 0$. We discard a passing equation $f$ if another passing equation $g$ uses the same transformation and $\mathcal B(g)\subsetneq\mathcal B(f)$. A shorter equation using only $\cos x$ remains a distinct explanation.

\paragraph{Testing agreement on new inputs.}
We sample coordinates independently to form 2,000 inputs within the observed ranges and 2,000 over wider ranges. On these unlabeled inputs we compare each pair of surviving equations. With rounding alone, we require NMSE below $10^{-10}$ on both sets, using each equation in turn as the reference. Appendix~\ref{app:sr_numerics} specifies the required overlap of finite predictions. A lone survivor passes by default.

\begin{table*}[t]
\centering
\newcommand{\swatch}[2]{\begingroup\setlength{\fboxsep}{0pt}\setlength{\fboxrule}{.38pt}\fcolorbox[HTML]{#2}{#1}{\rule{0pt}{5.25pt}\hspace{7.25pt}}\endgroup\hspace{3pt}}
\begin{minipage}[c]{.535\textwidth}
\caption{Symbolic accuracy and token use on LLM-SRBench. Best in bold, second best underlined.}
\label{tab:standalone}
\centering
\setlength{\tabcolsep}{2.3pt}
\renewcommand{\arraystretch}{1.12}
\begin{tabularx}{\linewidth}{@{}Lrrrr@{}}
\toprule
\textbf{Terra} & Transform & Synth & Overall & Tokens/task \\
\midrule
\swatch{D9EAFC}{87AED7}LLM-SR & 35.1\% & 0.0\% & 16.3\% & 155,690 \\
\swatch{FFE5CF}{EBAA7D}IGSR & 27.0\% & 0.8\% & 12.9\% & 151,890 \\
\swatch{AFE2CB}{78BA9B}SR-Scientist & \textbf{95.5\%} & 13.2\% & 51.3\% & \underline{53,608} \\
\swatch{FFC7A1}{DB9668}SRHarness & \textbf{95.5\%} & \underline{21.7\%} & \underline{55.8\%} & 895,544 \\
\oursrow \swatch{A8CCF1}{6D9BCC}\method{} & \underline{87.4\%} & \textbf{38.8\%} & \textbf{61.3\%} & \textbf{6,593} \\
\midrule
\textbf{Luna} & Transform & Synth & Overall & Tokens/task \\
\midrule
\swatch{D9EAFC}{87AED7}LLM-SR & 39.6\% & 0.0\% & 18.3\% & 215,926 \\
\swatch{FFE5CF}{EBAA7D}IGSR & 9.9\% & 0.8\% & 5.0\% & 156,189 \\
\swatch{AFE2CB}{78BA9B}SR-Scientist & \underline{56.8\%} & 0.8\% & \underline{26.7\%} & \underline{111,721} \\
\swatch{FFC7A1}{DB9668}SRHarness & 55.0\% & \underline{2.3\%} & \underline{26.7\%} & 1,176,889 \\
\oursrow \swatch{A8CCF1}{6D9BCC}\method{} & \textbf{66.7\%} & \textbf{29.5\%} & \textbf{46.7\%} & \textbf{10,079} \\
\bottomrule
\end{tabularx}
\end{minipage}\hfill%
\begin{minipage}[c]{.44\textwidth}
\centering
\makeatletter
\def\@captype{figure}
\makeatother
\captionsetup{type=figure,skip=4pt}
\includegraphics[width=\linewidth]{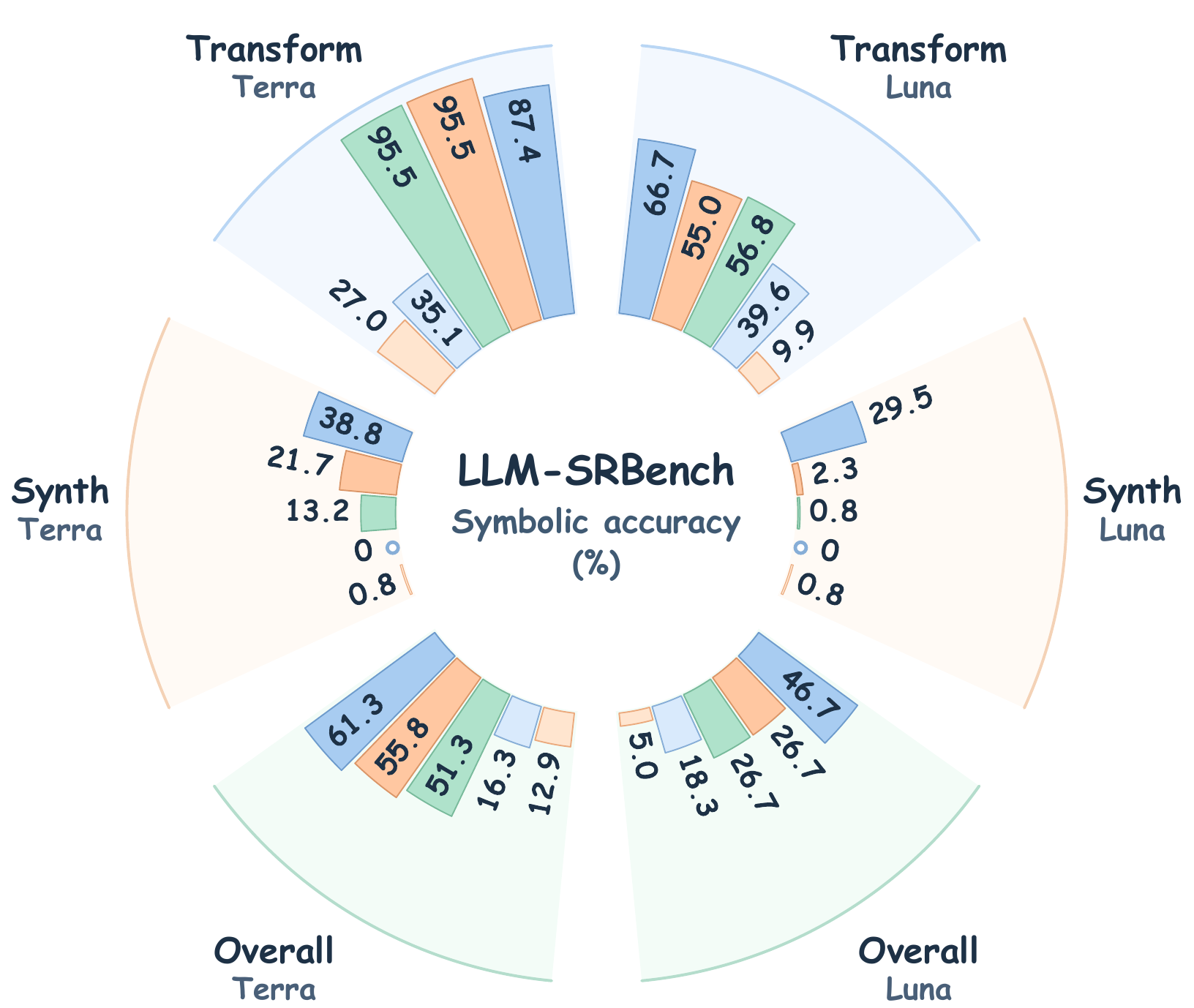}
\caption{Symbolic accuracy by suite and model.}
\label{fig:accuracy_ring}
\end{minipage}
\Description{The radial chart shows the table's symbolic accuracy values with Terra on the left and Luna on the right. The upper sectors show Transform, the middle sectors Synth, and the lower sectors both suites combined.}
\end{table*}

\subsection{Stopping and accepting an equation}
\label{sec:certifier}

\paragraph{When to stop.}
When the fits agree, the solver looks for competitors and rechecks any expanded pool. After at least one LLM call, \method{} stops early if the fits agree and share the same transformation $\mathcal T$ and terms $\mathcal B$. Coefficients may differ. With several structures, we require agreement within each of two consecutive rounds. At the budget limit we use the last completed round.

\paragraph{When to accept.}
\rcert{} abstains if no fit survives or if survivors disagree. Otherwise it selects a compact fit, avoiding large canceling terms, and fixes its structure and coefficients. To avoid adapting to holdout results~\citep{dwork2015holdout}, we test once and never feed holdout residuals back into search. We accept only if it passes the same finiteness and uncertainty checks on $H$ and $\rho_H(\hat f)\leq1$.

\paragraph{External agents.}
For external agents, \rcert{} stops at the first agreeing batch and tests one fixed equation. The agent generates its own candidates. Verification requires no extra LLM calls.

\section{Experiments}
\label{sec:exp}

\begingroup
\captionsetup{skip=6pt}
\setlength{\dbltextfloatsep}{14pt plus 2pt minus 2pt}
\setlength{\dblfloatsep}{19pt plus 2pt minus 2pt}
\setlength{\intextsep}{12pt plus 2pt minus 1pt}
\begin{figure*}[!t]
  \centering
  \includegraphics[width=\textwidth]{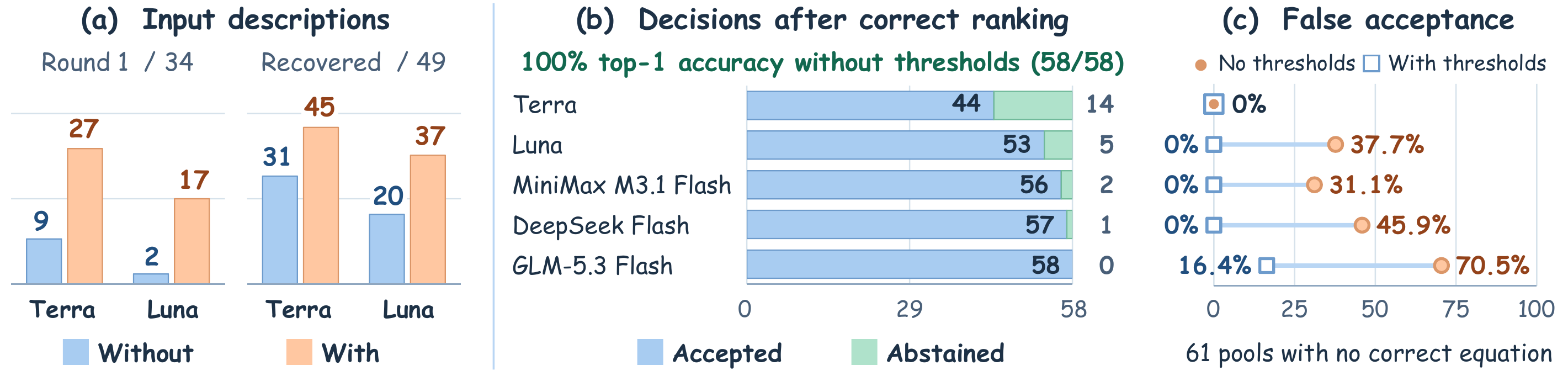}
  \caption{How descriptions affect recovery and how judges decide whether to accept their top choice.}
  \Description{Input descriptions raise first-round matches from 9 to 27 for Terra and 2 to 17 for Luna, and final recoveries from 31 to 45 and 20 to 37. All five judges rank correctly in 58 of 58 eligible pools without thresholds. Terra, Luna, MiniMax, DeepSeek and GLM accept 44, 53, 56, 57 and 58 of those choices and abstain on 14, 5, 2, 1 and 0. In pools with no correct candidate, false acceptance rates are 0, 37.7, 31.1, 45.9 and 70.5 percent. With thresholds these rates are zero for the first four judges and 16.4 percent for GLM.}
  \label{fig:summary}
\end{figure*}

\subsection{Experimental setup}
\label{sec:setup}

\paragraph{Tasks and models.}
We test five systems with GPT-6.1-Terra and GPT-6-Luna on all 240 LLM-SRBench tasks~\citep{shojaee2025llmsrbench}. LSR-Transform has 111 transformed physics problems. LSR-Synth has 129 problems in four domains. For ranking and stopping, we use ERBench-60, a sample of 60 ERBench families with anonymized variables~\citep{kahlmeyer2026erbench}.

\paragraph{Implementation details.}
All five systems use high reasoning effort. In Table~\ref{tab:standalone}, LLM-SR samples up to 200 programs per task, SR-Scientist makes up to 75 calls and SRHarness runs for up to 30 rounds~\citep[Appendices~A.2 and~A.4]{yu2026srharness}. IGSR uses 30 tree expansions and a maximum depth of ten~\citep[Appendix~I.2]{saveliev2026igsr}. In a separate comparison, SRHarness and \method{} search the same 80\% of observations with up to 200,000 tokens and 900 seconds per task (Appendix~\ref{app:time_details}).

\paragraph{Equation recovery and cost.}
Symbolic accuracy (SA) is the fraction of tasks for which the returned equation is equivalent to the reference. A correct equation counts even if the system abstains. Missing outputs count as errors. GPT-6.2-Sol grades equivalence under sign assumptions without seeing system names. In the separate SRHarness comparison, GPT-6.2-Astra agrees with Sol on 956 of 959 nonempty outputs. We average recorded input and output tokens per task, excluding grading. Brackets give paired 95\% bootstrap intervals over source problems, and $p$-values are Holm-adjusted.

\paragraph{Acceptance.}
Systems that return identical equations have the same SA even if they disagree on every acceptance decision. We therefore measure \emph{coverage}, the fraction of runs that end in acceptance, and \emph{precision}, the fraction of accepted equations that are correct. Their product, \emph{yield}, is the fraction of runs with a correct acceptance.

\paragraph{Separating search from selection.}
Replaying the pool of fits from one run holds candidates and coefficients fixed across decision rules. Each numerical rule submits at most one fit per pool and accepts it only if it passes the holdout. In the end-to-end ablations we rerun search, so changing a rule can also affect subsequent proposals and stopping.

\subsection{Main results on LLM-SRBench}
\label{sec:exp_end_to_end}

\paragraph{Overall performance.}
\method{} achieves the highest symbolic accuracy with both models (Table~\ref{tab:standalone}, Figure~\ref{fig:accuracy_ring}). It recovers 147 of 240 equations with Terra and 112 with Luna, \textbf{13 and 48 more} than the strongest baseline for each model.

\paragraph{Performance across task families.}
On Synth, \method{} recovers 50 of 129 equations with Terra and 38 with Luna. The strongest baseline, SRHarness, recovers 28 and three. The corresponding gains are \textbf{17.1 and 27.1 percentage points} (pp). On Transform, \method{} leads with Luna but falls nine equations short of both SRHarness and SR-Scientist with Terra. Ten of the 14 equations it misses with Terra come from just two source formulas.

\paragraph{Search efficiency.}
In Table~\ref{tab:standalone}, \method{} uses the fewest recorded tokens, \textbf{0.74\%} of the SRHarness total with Terra and \textbf{0.86\%} with Luna. Early agreement lets the solver stop requesting proposals. Of the 232 runs ending in acceptance, 193 need at most two LLM calls. Of the 248 ending in abstention, 230 use all five.

In a separate comparison, we give SRHarness the same observations and the same time and token limits as \method{} (Appendix~\ref{app:time_details}). \method{} leads by 9.2~pp with Terra and 16.7~pp with Luna, using 4.4\% and 6.8\% as many recorded tokens, respectively.

\paragraph{Failure analysis.}
In \textbf{143 of 221} unsuccessful runs, no candidate passes the pointwise check. This happens more often with Luna than with Terra (89 vs.\ 54 runs). Once a compatible candidate is available, the two models recover the reference at similar rates (74.2\% and 79.0\%).

In the remaining 78 failures, at least one fit passes the pointwise check, yet the returned equation is wrong. Of these, 76 occur on Synth, where several equations can explain the same observations (Section~\ref{sec:competition}).

\begin{table}[!t]
\caption{Pointwise tolerances in ranking\\and acceptance.}
\label{tab:allowance_pools}
\centering
\setlength{\tabcolsep}{2.2pt}
\renewcommand{\arraystretch}{1.19}
\begin{tabularx}{\columnwidth}{@{}Lrrrr@{}}
\toprule
\multicolumn{5}{@{}l}{\textbf{A}\enspace\emph{Wrong fits at equal retention}} \\
\addlinespace[1pt]
Suite & Kept & NMSE & $\rho_J$ & Reduction \\
\midrule
ERBench-60 & 113/1,201 & 22 & \textbf{7} & 68.2\% \\
Transform & 351/443 & 17 & \textbf{3} & 82.4\% \\
\midrule
\multicolumn{5}{@{}l}{\textbf{B}\enspace\emph{Acceptance under different tolerances}} \\
\addlinespace[1pt]
Tolerance & Tested & Correct & Wrong & Yield \\
\midrule
One per pool & 102 & 94 & 1 & 23.2\% \\
One per equation & 137 & 117 & 6 & 28.8\% \\
One per row & 178 & 158 & 5 & 38.9\% \\
\oursrow \textbf{Row and equation} & 202 & \textbf{181} & 10 & \textbf{44.6\%} \\
\midrule
Shuffled rows & 107--110 & 82--87 & 7--8 & 20.2--21.4\% \\
\bottomrule
\end{tabularx}
\end{table}

\subsection{From proposing equations to judging them}
\label{sec:language}

\paragraph{Where language helps.}
Descriptions help from the first round. We vary only the input descriptions on 49 tasks, 46 of them from Transform. On the 34 tasks unsolved by the initial library, descriptions at least triple first-round matches for both models (Figure~\ref{fig:summary}a). By the end of search, both models also recover more equations with descriptions than without (both $p<.001$).

\paragraph{Same ranking accuracy, different decisions.}
Equal ranking does not mean equal acceptance. We ask five judges to name the best equation even if they abstain, giving all of them the same diagnostics for 119 ERBench-60 pools without descriptions or thresholds. All five rank a correct equation first in \textbf{all 58 pools} that contain one, yet some abstain from accepting it (Figure~\ref{fig:summary}b). They differ far more on the 61 pools where every candidate is wrong. Terra accepts none and GLM accepts 43 (Figure~\ref{fig:summary}c).

Ranking is relative, whereas acceptance asks whether even the best candidate is good enough. When all five name the same wrong equation, their votes still split in \textbf{31 of 41} pools. The holdout would block every wrong acceptance. \rcert{} keeps as many correct equations as the best of these judges after the holdout, without errors or LLM calls.

\paragraph{How thresholds affect acceptance.}
Adding thresholds such as $\rho_J\leq1$ to the prompt cuts wrong acceptances from \textbf{113 to 11} at little cost in correct ones. The judges' first choice rarely changes. They had already chosen a candidate and lacked a criterion for accepting it. A written rule narrows the differences between judges but does not remove them, and all remaining errors come from GLM (Appendix~\ref{app:time_language}).

\begin{figure*}[!t]
  \centering
  \includegraphics[width=\textwidth]{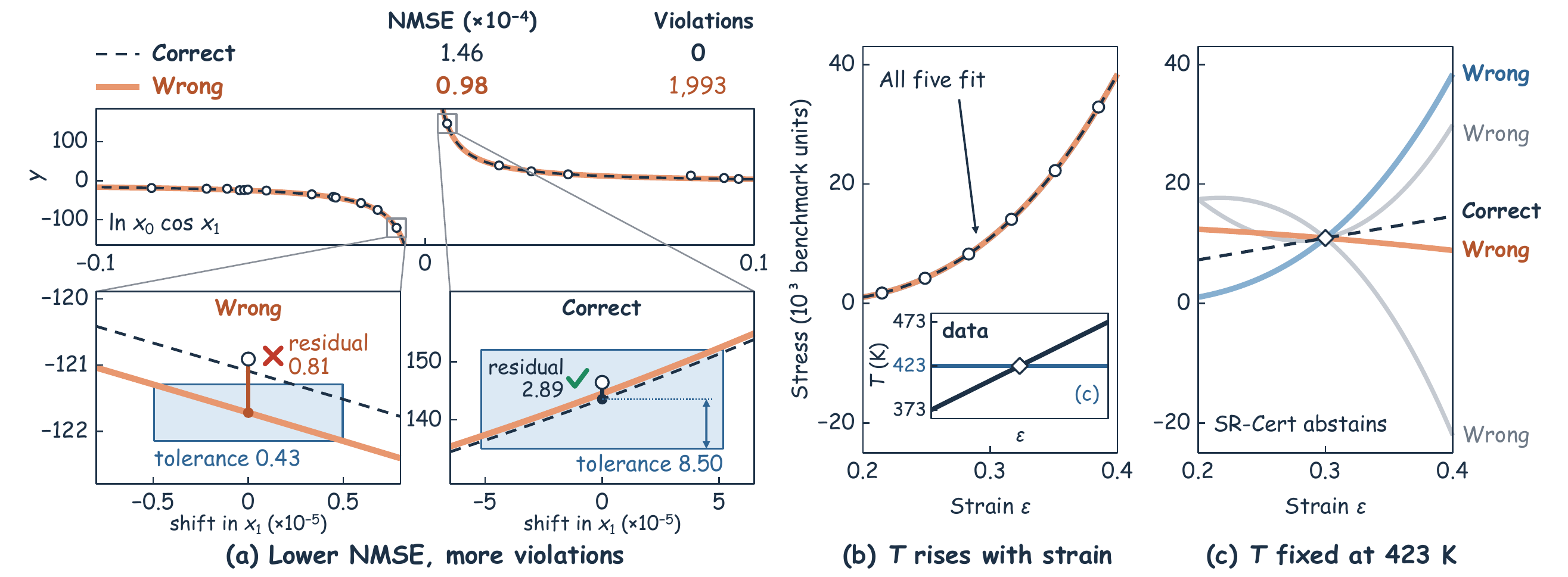}
  \caption{Two ways a low-error fit can be wrong. (a) The fit with lower NMSE violates 1,993 pointwise tolerances (blue boxes). (b,~c) Five equations fit the observations within tolerance but predict different stresses when temperature $T$ is held fixed.}
  \Description{Left: the correct equation is closer on 1,999 of 2,000 points, with NMSE 1.46e-4 and no violations. The wrong fit is closer on one point, with NMSE 0.98e-4 and 1,993 violations. A curve shows 20 points near a pole, one of which contributes 98.3 percent of the squared error of the correct equation. One enlargement shows the wrong fit with residual 0.81 outside a tolerance of 0.43. The other shows the correct equation with residual 2.89 within a tolerance of 8.50. Middle: five stress equations overlap on the data, where an inset shows temperature rising with strain. Right: at 423 K the five curves meet only at strain 0.3. At strain 0.4 the correct equation gives 14,587 and the wrong ones give 38,387, 29,894, 8,878 and -22,072.}
  \label{fig:pointwise_limits}
\end{figure*}

\subsection{From global error to pointwise compatibility}
\label{sec:error_evidence}

\paragraph{Comparing rankings at equal retention.}
Table~\ref{tab:allowance_pools}A ranks the same fits by each score. At equal retention on ERBench-60 and Transform, $\rho_J$ removes \textbf{most of the wrong fits} that NMSE keeps and introduces no new errors.

\paragraph{Why scale each residual?}
Dividing the largest residual by the target standard deviation brings no consistent improvement over NMSE (Table~\ref{tab:scores}). Looking at the worst point helps most when its error is judged against what rounding allows there.

Figure~\ref{fig:pointwise_limits}a shows why the size of a residual alone can be misleading. The reference is closer to the data than the wrong fit on \textbf{1,999 of 2,000} points, yet its NMSE is higher because one point near a pole dominates its squared error. Rounding the input explains that residual, which lies well within its tolerance. The wrong fit violates 1,993 tolerances, some with much smaller residuals. Appendix~\ref{app:matched_scores} gives both equations.

\paragraph{Matching tolerances to observations.}
Table~\ref{tab:allowance_pools}B holds candidates and holdouts fixed across 406 pools. Allowing the tolerance for each equation to vary across observations raises yield by \textbf{15.8 pp} $[10.3,21.5]$. Sharing each observation's tolerance across equations avoids a few errors but loses more correct acceptances. Shuffling tolerances across observations cuts correct acceptances by more than half.

On Synth, 81 of the 172 fits within tolerance at every observation are wrong, close to the 84 errors under NMSE (Table~\ref{tab:scores}). We next ask whether these fits disagree with other candidates on new inputs.

\subsection{When compatible equations disagree}
\label{sec:competition}

\paragraph{What a single NMSE cutoff misses.}
For all 480 \method{} outputs, we recompute validation NMSE and test on $H$ offline, including cases where \rcert{} abstained. Of 259 correct equations, 71 exceed the validation NMSE cutoff of $10^{-13}$ yet pass the pointwise check on $J$. \rcert{} accepts \textbf{54 of these 71}.

Yet 31 wrong equations meet the NMSE cutoff and pass the pointwise checks on both $J$ and $H$. In \textbf{29 of these 31} cases, surviving equations disagree on new inputs and \rcert{} abstains. Any validation NMSE cutoff that retained even one of those 54 correct equations would also retain all 29 errors.
\paragraph{What agreement adds beyond the holdout.}
On Synth, 140 equations pass both pointwise checks. When the pool passes the agreement check, 60 of 70 are correct (\textbf{85.7\%}). When the fits disagree, only 21 of 70 are correct (\textbf{30.0\%}). A holdout from the same trajectory can leave competing equations indistinguishable (Appendix~\ref{app:decisions}).

Across both suites, dropping agreement in this replay leads to 49 more wrong acceptances and 28 more correct ones. Dropping only the holdout adds six of each (Appendix~\ref{app:ablation}).

\begin{table}[!ht]
\caption{Holdout outcomes by selection rule.}
\label{tab:policy_counts}
\centering
\setlength{\tabcolsep}{1.8pt}
\renewcommand{\arraystretch}{1.28}
\begin{tabularx}{\columnwidth}{@{}Lrrrr@{}}
\toprule
Rule & Accepted & Correct & Wrong & Precision \\
\midrule
\multicolumn{5}{@{}l}{\textbf{A}\enspace\emph{Selection from fixed LLM-SRBench pools}} \\
\addlinespace[1pt]
NMSE filter & 208 & 184 & 24 & 88.5\% \\
Pointwise filter & 308 & \textbf{253} & 55 & 82.1\% \\
\oursrow \textbf{\method{}} & 232 & 221 & \textbf{11} & \textbf{95.3\%} \\
\midrule
\multicolumn{5}{@{}l}{\textbf{B}\enspace\emph{Selection with 78 holdout tests on LSR-Synth}} \\
\addlinespace[1pt]
NMSE & 70 & 43 & 27 & 61.4\% \\
Max. ratio~$\rho_J$ & 71 & 47 & 24 & 66.2\% \\
LLM-SR-UQ~\citep{cham2026structural} & 68 & 49 & 19 & 72.1\% \\
EIC fitness~\citep{yu2026eic} & 71 & 54 & 17 & 76.1\% \\
\oursrow \textbf{\method{}} & 70 & \textbf{60} & \textbf{10} & \textbf{85.7\%} \\
\bottomrule
\end{tabularx}
\end{table}

\begin{table*}[t]
\caption{Component ablations of \method{} on LLM-SRBench.}
\label{tab:components}
\centering
\setlength{\tabcolsep}{1.75pt}
\renewcommand{\arraystretch}{1.12}
\begin{tabular*}{\textwidth}{@{\extracolsep{\fill}}l*{10}{r}@{}}
\toprule
\textbf{Stage} & \multicolumn{4}{c}{\textbf{Terra}} & \multicolumn{4}{c}{\textbf{Luna}} & \multicolumn{2}{c}{\textbf{Both models}} \\
\cmidrule(r){1-1}\cmidrule(lr){2-5}\cmidrule(lr){6-9}\cmidrule(l){10-11}
Variant & Transform & Synth & Overall & \shortstack[r]{Tokens/\\task} & Transform & Synth & Overall & \shortstack[r]{Tokens/\\task} & Coverage & Precision \\
\midrule
\oursrow \begin{tabular}{@{}l@{}}\textbf{Full system}\\\textbf{\method{}}\end{tabular} & \textbf{87.4\%} & \textbf{38.8\%} & \textbf{61.3\%} & 6,593 & 66.7\% & \textbf{29.5\%} & \textbf{46.7\%} & 10,079 & 48.3\% & 95.3\% \\
\midrule
\begin{tabular}{@{}l@{}}\textbf{Proposal}\\No task description\end{tabular} & 70.3\% & 29.5\% & 48.3\% & 6,923 & 45.0\% & 24.0\% & 33.8\% & 10,701 & 37.9\% & 94.0\% \\
\addlinespace[3pt]
\begin{tabular}{@{}l@{}}\textbf{Solver}\\Greedy term selection\end{tabular} & \textbf{87.4\%} & 12.4\% & 47.1\% & 7,425 & \textbf{69.4\%} & 12.4\% & 38.8\% & 11,230 & 39.8\% & 94.2\% \\
\addlinespace[3pt]
\begin{tabular}{@{}l@{}}\textbf{Verification}\\Global NMSE filter\end{tabular} & 86.5\% & 20.2\% & 50.8\% & 7,628 & 65.8\% & 17.8\% & 40.0\% & 11,153 & 32.5\% & \textbf{98.7\%} \\
\addlinespace[3pt]
\begin{tabular}{@{}l@{}}\textbf{Verification}\\No agreement check\end{tabular} & \textbf{87.4\%} & 38.0\% & 60.8\% & \textbf{5,349} & 66.7\% & 27.1\% & 45.4\% & \textbf{8,534} & 64.0\% & 80.5\% \\
\bottomrule
\end{tabular*}
\end{table*}

\paragraph{Comparing selection rules.}
Table~\ref{tab:policy_counts}A lets each rule select a fit from the same pool. The pointwise filter alone accepts more correct and more wrong fits than NMSE. With pruning, agreement and representative selection, \method{} accepts \textbf{37 more correct and 13 fewer wrong fits} than NMSE.

On Synth, each rule selects 78 of the same 258 predictions for a holdout test (Table~\ref{tab:policy_counts}B). Both \method{} and NMSE accept 70 equations. Only \textbf{10 are wrong} for \method{}, compared with 27 for NMSE. Across both suites, fixing the number of acceptances at 232 gives 11 errors for \method{}, 24 for $\rho_J$ alone and 40 for NMSE. Transform leaves few errors for any rule to remove.

\paragraph{Which errors agreement avoids.}
Materials tasks account for the net gap in errors (Figure~\ref{fig:allocation}). NMSE accepts 17 wrong materials fits and \method{} none. Matching quotas by domain and model reduces the precision gain on Synth from 24.3 to 5.7 pp. Agreement thus helps most by recognizing problems whose data cannot settle the equation.

\paragraph{What errors remain.}
Of the 11 wrong acceptances, \textbf{five} have the form of the reference apart from a negligible extra, such as a constant near $10^{-8}$. The other \textbf{six} replace a function with one that matches it over the observed range. On \texttt{CRK2} and \texttt{PO3}, Terra and Luna accept the same wrong form, so a second model would not have caught the error. The data do not separate the two functions.

\paragraph{Why materials data cannot settle the equation.}
In \texttt{MatSci6}, as in all 25 materials tasks, temperature rises linearly with strain, $T\approx(273+500\varepsilon)$\,K (Figure~\ref{fig:pointwise_limits}b)~\citep{xia2026functionevolve}. Along this line, Terra's stress equation $c_0+c_1T^3+\varepsilon^2(c_2+c_3T)$ reduces to a cubic in strain. This fit and a strain-only cubic from the same pool pass every holdout check. Once temperature is fixed, they predict opposite responses to strain (Figure~\ref{fig:pointwise_limits}c). On unlabeled probes, \textbf{274 of 276 pairs} of surviving fits disagree and \method{} abstains. Without the check, Terra's incorrect fit would be accepted.

\paragraph{When agreement misses an error.}
Of the ten wrong Synth acceptances, seven had multiple survivors that agreed on the probes and three had just one survivor. Nine pass the benchmark's extrapolation tests before simplification. These follow the training trajectory for all 104 dynamical tasks~\citep[Appendix~A.2]{shojaee2025llmsrbench}. We therefore simulate new initial states using the reference equation after search.

\texttt{PO42} gives acceleration from position $x$, velocity $v$ and time $t$. Luna combines $vx$, $vx^3$ and $vx^{4.71}$ (rounded) to approximate $v\sin x$. With refined coefficients, this equation falls within tolerance at \textbf{all 500 points} from $(x,v)=(1,0)$ and at \textbf{none} from $(1.5,0.5)$. The two trajectories visit disjoint ranges of $x$, and the approximation holds only on the first.

\paragraph{New initial states.}
The same pattern holds across 44 other Synth tasks. Of ten wrong fits, seven pass from the training initial state. Spreading the same number of points over four new states rules out \textbf{all ten}. With the number of points fixed, their variety is what exposes these errors. Most correct fits still pass, and 54 of 57 do once their coefficients are refined (Appendix~\ref{app:states}).

\subsection{Component ablations and transfer}
\label{sec:ablations}\label{sec:transfer}\label{sec:exp_verifier}

Table~\ref{tab:components} compares 480 runs per variant with the same splits, seeds and limits (Appendix~\ref{app:ablation}). The first three ablations mainly affect recovery. Removing agreement mainly affects precision.

\paragraph{Task descriptions.}
Removing descriptions while retaining variable names and numerical feedback costs each model \textbf{31 recoveries}, mostly on Transform. Coverage falls by about ten points but precision barely changes. With weaker proposals, the verifier abstains more often and its acceptances remain reliable.

\paragraph{Combining terms.}
Greedy selection keeps only the best extension at each step. It makes little difference on Transform but recovers only \textbf{32 Synth equations versus 88} for the full solver, with the largest loss on oscillators. The gap remains when all strategies receive identical proposals (Appendix~\ref{app:ablation}), so it comes from how the solver combines terms.

\paragraph{Pointwise verification.}
Replacing the pointwise check with the validation NMSE cutoff during search costs \textbf{41 recoveries}, nearly all on Synth. The NMSE filter achieves 98.7\% precision but accepts only 154 correct equations, compared with 221 for \method{}.

\paragraph{Candidate agreement.}
Removing agreement changes overall SA by less than one percentage point across both models. Yet \textbf{49 of the 75} additional acceptances are wrong, lowering precision from 95.3\% to 80.5\%. Most of the added errors occur on materials and reactions.

\paragraph{Earlier stopping and equation selection.}
\rcert{} can also stop another system's search. In SRHarness replays on ERBench-60, replacing NMSE stopping with \rcert{} raises correct acceptances from 44 to 72 for Terra and from 13 to 21 for Luna. Letting \rcert{} select the equation raises them further. SRHarness often continues after success. In 100 runs it already ranks a correct equation first when \rcert{} stops, and in \textbf{96 of these} it searched on.

\paragraph{Running \rcert{} inside other agents.}
We run each of the four baselines in Table~\ref{tab:standalone} with \rcert{} on the same 240 tasks. Compared with the original agents, the versions with \rcert{} recover more equations in \textbf{seven of eight} agent--model pairs. Six of these seven also use fewer recorded tokens (Figure~\ref{fig:agent_transfer}). Across 1,920 runs per condition, SA rises from 26.6\% to 33.0\% and total recorded token use falls by \textbf{31.4\%}.

SRHarness with Luna shows the largest gain. It recovers 101 of 240 equations with \rcert{}, up from 64 in Table~\ref{tab:standalone}, a gain of \textbf{15.4~pp} with 27.0\% fewer recorded tokens.
\endgroup

\section{Conclusion}
\label{sec:conclusion}

An LLM can suggest a missing term and even rank the correct equation first, yet still struggle to decide whether to accept it. \method{} leaves this decision to a numerical verifier. Pointwise tolerances preserve correct equations that amplify rounding errors. Comparing the surviving equations on new inputs exposes disagreements that even a holdout can miss. On LLM-SRBench, \method{} recovers the most equations and uses the fewest recorded tokens with both models. Of the 232 equations it accepts, 221 are correct (95.3\%).

With \rcert{}, six of eight agent--model pairs recover more equations with fewer recorded tokens. Yet a holdout from the same trajectory can leave competing equations indistinguishable. Observations from a new initial state can separate them.

\section*{Limitations}
\label{sec:limitations}

\rcert{} checks whether an equation is consistent with the available observations and the alternatives found by search. It does not prove uniqueness. When all observations follow one trajectory, distinct equations may remain indistinguishable until tested from new initial states. The pointwise tolerances also require a reasonable noise model. Declaring half the true noise scale blocks every acceptance in our test (Appendix~\ref{app:matched_scores}). \method{} trades fewer LLM tokens for more local numerical computation, and our component ablations use one run per task and condition.

\section*{Use of AI tools}
We used AI tools, including OpenAI Codex and Anthropic Claude, to assist with coding and with polishing the text. Section~\ref{sec:setup} describes the models used in the experiments and for symbolic grading.

\renewcommand{\bibfont}{\fontsize{10pt}{12pt}\selectfont\raggedright\interlinepenalty=10000}
\setlength{\bibsep}{4pt plus 1pt minus 1pt}
\bibliographystyle{ACM-Reference-Format}
\bibliography{references}

\appendix
\setlength{\parskip}{1.5pt plus 0.5pt minus 0.5pt}
\setlength{\intextsep}{10pt plus 2pt minus 2pt}
\renewcommand{\arraystretch}{1.1}
\setlength{\textfloatsep}{10pt plus 2pt minus 2pt}
\captionsetup{skip=4pt}
\section{Search and Numerical Verification}
\label{app:sr_numerics}

\paragraph{Search and verification data.}
We split non-holdout rows 80:20 for fitting and validation. Beam search uses up to 1,200 fitting rows, six terms and width 30 per stratum. We check up to 4,000 rows in $J$, or 16,000 for external pools. We allow five calls, each proposing up to six terms and two reversible transformations. The solver can multiply terms by inputs.

\paragraph{Input and target uncertainty.}
We read the storage type or infer \texttt{float32} if all inspected values are exactly representable in it. For \texttt{float32}, $u_x=u_y=2^{-24}$ and $s_y=2^{-149}$. For \texttt{float64} all three are zero. We treat zero inputs as exact. No LLM-SRBench input is subnormal. We evaluate in double precision with $u_w=2^{-53}$. Absolute noise bounds $a_x,a_y$ and relative bounds $\nu_x,\nu_y$ default to zero.
For $m$ noisy entries and tail probability $\alpha$, we use
\begin{equation}
\begin{aligned}
  z &= \Phi^{-1}(1-\alpha/(2m)),\\
  b_i &= (u_y+\nu_y)|y_i|+a_y+s_y,\\
  \Delta x_{ik} &= (u_x+\nu_x)|x_{ik}|+a_x.
\end{aligned}
\label{eq:base_tau}
\end{equation}
We use supplied bounds directly and multiply Gaussian standard deviations by $z$.
For multiplicative noise bounded by $q<1$ relative to the true target, $\nu_y=q(1+u_y)/(1-q)$ gives a bound relative to the stored target.

\paragraph{Propagation through a fitted equation.}
For an additive fit with $K$ terms, write $\phi_{ij}=\phi_j(x_i;\theta_j)$ and $\eta=2^{-1074}$.
Let $D_{ijk}$ be the signed derivative of term $j$ with respect to input $k$ at $x_i$, $R_{ij}$ the remainder from derivative variation over the input interval, and $e_{ij}$ the bound on the term's evaluation error.
We compute
\begin{align*}
 I_i(f)&=\sum_k\left|\sum_j c_jD_{ijk}\right|\Delta x_{ik}
              +\sum_j|c_j|R_{ij},\\
 L_i&=|c_0|+\sum_j|c_j\phi_{ij}|,\\
 E_i(f)&=\sum_j|c_j|e_{ij}+2(K+1)u_wL_i+\eta.
\end{align*}
For each partial derivative, let $\ell_{ijk},h_{ijk}$ bound its range on $\mathcal X_i$. We compute $R_{ij}$ by summing
\[
 \Delta x_{ik}\max\{|D_{ijk}-\ell_{ijk}|,|h_{ijk}-D_{ijk}|\}
\]
over $k$ with upward rounding. For nonsmooth terms, invalid derivative intervals or expressions above 180 operations, we use the full interval deviation instead.

\paragraph{Evaluation roundoff.}
Evaluation starts with exact inputs and integers. Other constants $c$ have error $u_w|c|$. For $n$ summands $\zeta_j$ with error bounds $e_j$, the bound is $\sum_j e_j+(n-1)u_w\sum_j |\zeta_j|+\eta$.
For products we iterate $|\zeta_1|e_2+|\zeta_2|e_1+e_1e_2+u_w|\zeta_1\zeta_2|+\eta$ with outward rounding. For unary functions and powers we take the largest deviation from the computed value $\zeta$ to the endpoints of the propagated interval, then add $2u_w|\zeta|+\eta$. Integer powers $p$ use $\max(1,|p|-1)$ in place of 2. Absolute value and sign add no rounding term. For bounded functions we cap the bound at the range width when available.
For fixed equations we bound input error on the full expression, including any inverse transformation.

\paragraph{Why a true equation passes the residual check.}
Let $x_i^*,y_i^*$ denote the underlying values, with $y_i^*=f(x_i^*)$, and let $\tilde f(x_i)$ be the computed prediction. If the bounds hold,
\begin{align*}
 |\tilde f(x_i)-y_i|&\leq|\tilde f(x_i)-f(x_i)|\\
 &\quad+|f(x_i)-f(x_i^*)|+|y_i^*-y_i|\\
 &\leq E_i(f)+I_i(f)+b_i=\tau_i(f).
\end{align*}
For Gaussian noise, the union bound gives probability at least $1-\alpha$ that all $m$ errors lie within $z$ standard deviations.

\paragraph{Refinement and admissibility.}
With and without an intercept, we scale columns and apply least squares, three residual corrections and three weighted least-squares steps. From the best fit we take up to ten weighted minimax steps, stopping when $\rho_J$ improves by less than 1\%. On $J$, each term $j$ of an additive fit must satisfy
\begin{gather*}
   U_{ij}=\sum_k|D_{ijk}|\Delta x_{ik}+R_{ij}+e_{ij},\\
   \operatorname*{median}_{i\in J}\frac{U_{ij}}{\max(|\phi_{ij}|,10^{-300})}<1.
\end{gather*}
For fixed expressions on $J$ and the locked equation on $H$, we use $I_i(f)+E_i(f)$ and $f(x_i)$ in place of $U_{ij}$ and $\phi_{ij}$.

\paragraph{Survivors, agreement, and stopping.}
When survivors agree and the library is nonempty, we search for competitors in all active spaces. A timeout blocks acceptance that round. On each probe set, let $F_f$ and $F_g$ denote points where each equation is finite. We require $|F_f\cap F_g|\geq |F_f\cup F_g|/2>0$. Wider probes extend up to half the observed range per side, respecting sign constraints. For zero reference variance we require MSE below $10^{-10}$. With noise we require $|f(x)-g(x)|\leq \nu_y(|f(x)|+|g(x)|)+2a_y$ at every shared finite point.

Initialization counts toward consecutive rounds. Agreement is tested within each round. To choose a representative we rank fits by severe cancellation, term count, parameter count, expression length and $\rho_J$. We recheck simplifications before locking.

\section{Evaluation and Main Comparisons}
\label{app:time_details}

\paragraph{Tasks and splits.}
LLM-SRBench (\texttt{4f22d481}) has 111 Transform tasks and 44 oscillator, 36 reaction, 24 population and 25 materials tasks. Each Synth task has 4,000 training and 500 in-domain test rows. The last 500 points by time or strain form the extrapolation set. Across 125,000 materials rows, $T$ lies within $4.44\times10^{-5}$\,K of $273+500\varepsilon$~\citep[Section~5]{xia2026functionevolve}.

From ERBench revision \texttt{95bf15c} we draw a stratified sample of 60 scalar laws with 1--3 inputs and 3--15 SymPy operations using seed 20261203. We anonymize inputs and sample each law over its support, splitting 2,500 \texttt{float32} rows into 1,600 for fitting, 400 for validation and 500 for $H$.

\paragraph{Baseline configurations.}
In Table~\ref{tab:standalone}, LLM-SR and SR-Scientist use up to 2,000 rows. IGSR uses up to 4,000 with seed 42 and SRHarness uses all rows. Both split them 80:20 for fitting and validation. IGSR returns no equation twice with Terra and 26 times with Luna. On \texttt{I.44.4\_4\_0} the SR-Scientist adapter rejects a correct fit from each model because MSE exceeds $10^{29}$ despite NMSE of $2.68\times10^{-12}$. All 30 missing outputs count as errors.

We use 20,000 paired bootstrap draws over 56 Transform sources and 129 Synth tasks. In Table~\ref{tab:standalone}, the SA gains over SR-Scientist are 10.0~pp $[3.5,16.2]$ with Terra and 20.0~pp $[14.1,26.1]$ with Luna.

\paragraph{Additional comparison with SRHarness.}
We keep the \method{} runs from Tables~\ref{tab:standalone} and~\ref{tab:components} and rerun SRHarness as described in Section~\ref{sec:setup}. SRHarness recovers 125 of 240 equations with Terra and 72 with Luna. The SA gains for \method{} are 9.2~pp $[2.1,16.0]$ and 16.7~pp $[10.4,23.2]$. On Synth, \method{} recovers 50 equations versus 15 with Terra and 38 versus two with Luna. On the 203 tasks outside development, the gains are 14.3~pp $[7.8,20.6]$ and 19.7~pp $[13.3,26.4]$.

Reducing the SRHarness output reservation from 32,768 to 8,000 tokens at the first blocked call changes SA by less than one percentage point for either model.

\paragraph{Outcomes of the 480 runs.}
On Synth, \method{} recovers 60.4\% of population growth equations, 43.2\% of oscillators, 26.4\% of reactions and 4.0\% of materials equations. On Transform, SR-Scientist solves 11 of the 14 tasks \method{} misses with Terra. Across both suites, runs that accept an equation average 3,913 recorded tokens and those that abstain average 12,473.

\paragraph{Prediction on unseen rows.}
Without refitting, we require every official test row to meet 0.1\% relative tolerance or $10^{-9}$ absolute at zero, even on abstention. Missing or nonfinite outputs fail. On Synth extrapolation, \method{} and SRHarness pass 79 versus 42 tasks with Terra and 74 versus 22 with Luna. On Transform they pass 80 versus 92 and 65 versus 63.

\section{Language, Ranking and Acceptance}
\label{app:time_language}

\paragraph{Changing descriptions during search.}
We randomize prompt order within 46 Transform and three Synth pairs, allowing five rounds and 600 seconds. A first-round match in Figure~\ref{fig:summary}a requires NMSE below $10^{-10}$ against the reference on both probe sets. Descriptions win 15 pairs and lose one with Terra and win 17 with no losses for Luna. Of 17 timeouts, 16 occur without descriptions. Excluding all affected pairs leaves net gains of 6/40 and 13/42. In three repeats, descriptions raise SA from 61.9\% to 91.8\% for Terra and 38.1\% to 74.1\% for Luna. Swaps cost 12.9 and 21.1 pp.

\paragraph{Judging a pool.}
Two SRHarness searches per ERBench-60 family yield 119 nonempty pools. Five judges complete both prompts in Figure~\ref{fig:summary}b,c with one ordering, one response each and a 16,000-token cap. MiniMax M4 is incomplete. Both prompts omit descriptions and $H$ and give fit summaries, maximum, median and 95th percentile of $\rho_i$ and median relative uncertainty. The second requires finite values, $\rho_J\leq1$ and median relative uncertainty below one.

\begin{table*}[!t]
\caption{Correct and wrong acceptances by judge.}
\label{tab:judge_votes}
\centering
\begin{tabular*}{\textwidth}{@{\extracolsep{\fill}}l*{8}{r}@{}}
\toprule
& \multicolumn{4}{c}{No thresholds} & \multicolumn{4}{c}{With thresholds} \\
\cmidrule(r){2-5}\cmidrule{6-9}
& \multicolumn{2}{c}{Before $H$} & \multicolumn{2}{c}{After $H$} & \multicolumn{2}{c}{Before $H$} & \multicolumn{2}{c}{After $H$} \\
\cmidrule(r){2-3}\cmidrule(r){4-5}\cmidrule(r){6-7}\cmidrule{8-9}
Judge & Right & Wrong & Right & Wrong & Right & Wrong & Right & Wrong \\
\midrule
Terra & 44 & 0 & 43 & 0 & 42 & 0 & 42 & 0 \\
Luna & 53 & 23 & 50 & 0 & 51 & 0 & 51 & 0 \\
MiniMax & 56 & 19 & 52 & 0 & 53 & 0 & 53 & 0 \\
DeepSeek & 57 & 28 & 53 & 0 & 55 & 0 & 55 & 0 \\
GLM & 58 & 43 & 53 & 0 & 55 & 11 & 54 & 1 \\
\bottomrule
\end{tabular*}
\end{table*}

\paragraph{Checking the judges' choices.}
For Table~\ref{tab:judge_votes} we test each accepted fit on 500 unseen rows. A shared first choice in Section~\ref{sec:language} requires all five judges to name the same candidate index. Their votes split in 9 of 45 such pools where the choice is correct. Thresholds turn 104 wrong acceptances into abstentions, 94 with the same first choice.

With thresholds, GLM ranks correctly in 57/58 eligible pools, accepts one wrong fit in the remaining pool and ten in all-wrong pools. One error survives $H$. Choosing the eligible fit with lowest $\rho_J$ keeps 54 correct fits after $H$ and \rcert{} 53, both without errors.

\section{Pointwise Error Controls}
\label{app:matched_scores}

\paragraph{Ranking individual fits.}
Tables~\ref{tab:allowance_pools}A and~\ref{tab:scores} compare fixed SRHarness candidates on ERBench-60 and final SRHarness and \method{} outputs on LLM-SRBench. On ERBench-60, Transform and Synth, $J$ has 2,000, up to 4,000 and 3,200 rows. Valid scores leave 1,201/1,209, 443/443 and 508/516 fits.

\begin{table}[!ht]
\caption{Wrong fits among the same number\\kept per suite.}
\label{tab:scores}
\centering
\setlength{\tabcolsep}{2.5pt}
\begin{tabularx}{\columnwidth}{@{}Xrrrrr@{}}
\toprule
Suite & Kept & NMSE & Peak & RMS($\rho_i$) & $\rho_J$ \\
\midrule
ERBench-60 & 113 & 22 & 18 & 13 & \textbf{7} \\
Transform & 351 & 17 & 19 & 4 & \textbf{3} \\
Synth & 172 & 84 & 90 & \textbf{81} & \textbf{81} \\
\bottomrule
\end{tabularx}
\end{table}

All scores keep as many fits as pass $\rho_J\leq1$. Peak divides the largest residual by the target standard deviation. On Synth, $\rho_J$ drops 27 wrong fits selected by NMSE but adds 24 others.

\paragraph{The near-pole example.}
For $u=\ln x_0$ and $v=\cos x_1$, Figure~\ref{fig:pointwise_limits}a compares the reference with Luna's lowest-NMSE fit (rounded),
\begin{align*}
 f_* &= 1/(uv)-u-v/x_1,\\
 \hat f &= 1.006/[(u-0.489/x_1)v]-u-(v-0.083)/x_1.
\end{align*}
One point accounts for 98.3\% of the reference's squared error, and a shift of $1.92\times10^{-5}$ in $x_1$ explains its residual. We show 20 \texttt{NCT028} points with $|uv|<0.099$. Curves use $x_0=705.5$ and insets use the stored $x_0$ with separate vertical scales. Box half-width is $2^{-24}|x_1|$. Half-height $\tau_i(f)$ also covers $x_0$ and $y$.

\paragraph{Calibrating the search tolerances.}
Table~\ref{tab:allowance_pools}B averages $\tau_i(f)$ per pool, equation or row on $J$ alone. Targeting 18 submissions on 36 development pools gives multipliers of 3.16, 31.62 and 3.16 on a 17-point log grid from 0.01 to 100. The last two rules reach only 13 and 16 submissions. Three shuffles share a row permutation across fits in each pool and recalibrate to 56.23, 56.23 and 100.

Across 406 pools from 167 other sources, the full rule gains 5.7 pp in yield $[2.7,8.9]$ over one tolerance per row at a cost of five errors. With 20 separate calibration pools and 120 ERBench-60 test pools, the first four rules in Table~\ref{tab:allowance_pools}B accept 35, 34, 49 and 53 correct fits with five, six, zero and zero errors. The gain over one tolerance per equation is 15.8 pp ($p<.01$).

\paragraph{Propagation and roundoff.}
Of the 959 outputs in the additional SRHarness comparison, 428/456 correct and 64/503 wrong fits pass $J$ and $H$. We generate \texttt{float32} targets after uniform relative input perturbations on $J$. At bounds $10^{-4},10^{-3},10^{-2}$, the reference passes at the original inputs on 212, 178 and 170 of 240 tasks versus 209, 156 and 131 without the derivative remainder. On 12 ERBench families in \texttt{float64}, omitting roundoff cuts correct acceptances from 8/24 and 5/24 to zero.

\paragraph{Sensitivity to the noise model.}
On 76 Transform and 120 SRSD-Feynman tasks~\citep{matsubara2024srsd}, Terra has five rounds, 200,000 tokens and 600 seconds. We multiply all targets, including $H$, by $1+0.01\xi_i$ with $\alpha=0.01$ in Eq.~\eqref{eq:base_tau}. For standard Gaussian $\xi_i$ and a declared scale of 1\%, \method{} accepts \textbf{102/196} fits, 98 matching the reference within noise bounds on probes. Acceptance falls to zero when we declare 0.5\% on the same data or draw $\xi_i\sim t_3/\sqrt{3}$ with the 1\% Gaussian bound.

The three conditions produce 31, 45 and 55 timeouts, respectively. We also test the reference equations directly. Under the correct model 191/196 pass $J$ and $H$. Both misspecifications rule out every reference on $J$. Among the 123 tasks completed normally in all three runs, \method{} accepts 76 fits under the correct model and none under either misspecification.

\section{Selection and Candidate Agreement}
\label{app:decisions}

\paragraph{Selection within a pool.}
Table~\ref{tab:policy_counts}A takes the simplest fit per pool meeting either validation NMSE $\leq10^{-13}$, tuned on 20 pools, or admissibility and $\rho_J\leq1$. The full rule accepts 126 correct and four wrong fits with Terra, 95 and seven with Luna.

\paragraph{Selecting fits for the holdout.}
Each rule in Table~\ref{tab:policy_counts}B sends 78 of 258 Synth outputs to $H$. We repeat selection in 10,000 paired bootstrap draws over sources. Precision for \method{} exceeds that of NMSE by 24.3~pp $[8.9,39.7]$. Astra finds nine errors for \method{} and 27 for NMSE. On Transform, 166 tests give 159 correct and one wrong for NMSE, 165 and zero for $\rho_J$, and 161 and one for \method{}. At 232 acceptances in Section~\ref{sec:competition}, Synth receives 70 for \method{}, 96 for validation NMSE and 72 for $\rho_J$. All must have a compatible candidate and pass $H$. The error rate of \method{} is lower by 12.5 pp $[5.6,17.2]$ than for NMSE and 5.6 pp $[1.0,10.8]$ than for $\rho_J$.

\paragraph{Alternative scores.}
EIC combines stability, length and fit on $J$ using the published estimator~\citep[Appendix~B.1]{yu2026eic}. LLM-SR-UQ ranks by prediction spread across weighted structures on unlabeled probes~\citep{cham2026structural}. Restricting it to survivors after screening and pruning gives 63 correct and eight wrong acceptances in 78 tests.

\begin{figure}[!t]
\centering
\includegraphics[width=.94\columnwidth]{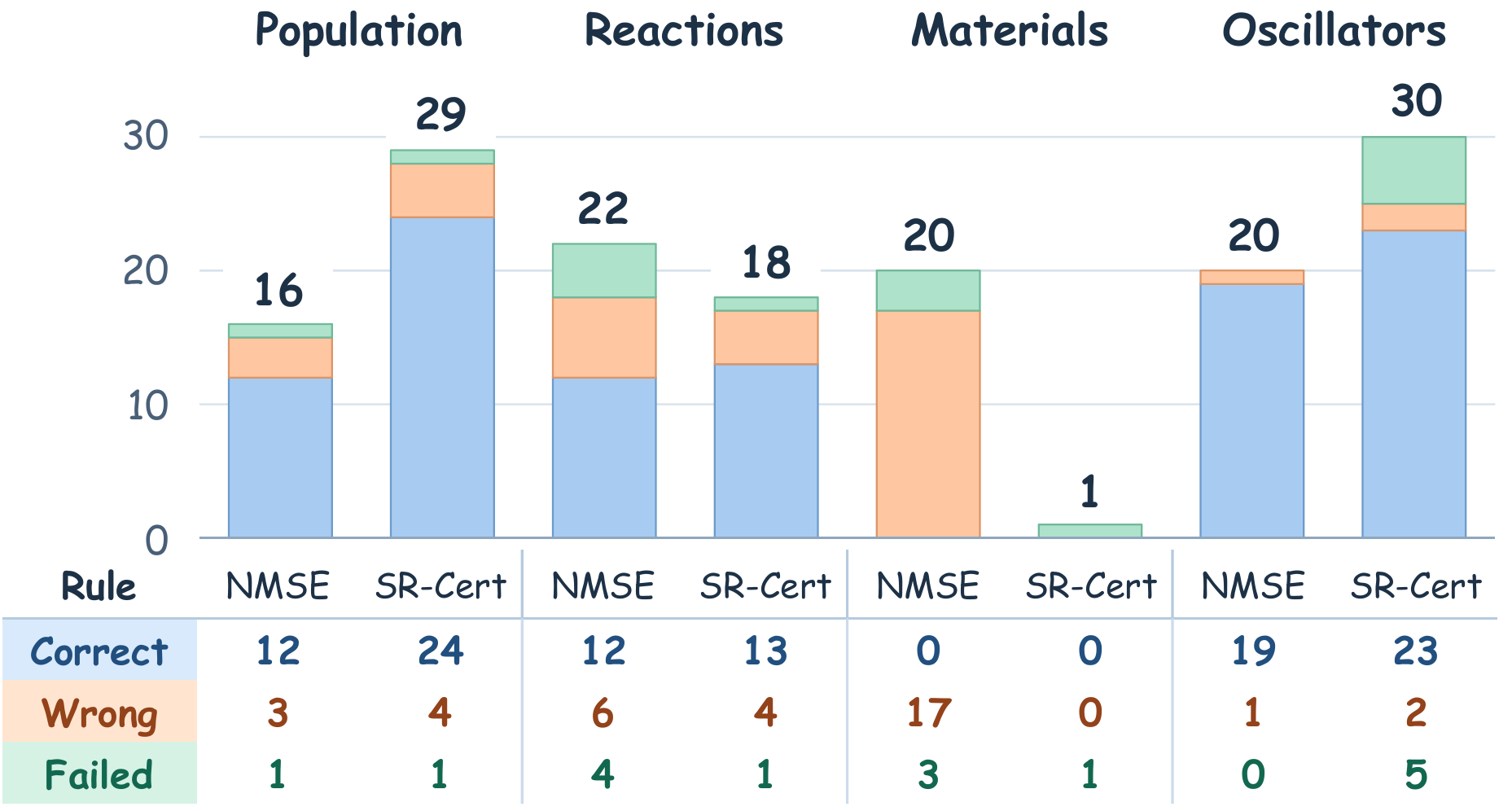}
\caption{How two rules allocate 78 Synth holdout tests.}
\Description{NMSE submits 16 population, 22 reaction, 20 materials and 20 oscillator fits. SR-Cert submits 29, 18, 1 and 30. In materials, NMSE accepts 17 wrong equations and SR-Cert accepts none.}
\label{fig:allocation}
\end{figure}

\paragraph{Holding the domain mix fixed.}
With quotas matched by domain and model, NMSE accepts 56 correct and 14 wrong fits, LLM-SR-UQ 57 and 13, EIC 62 and 11, and \method{} 60 and ten.

\paragraph{What agreement adds.}
Of 78 compatible Synth pools with agreement and 86 without, 70 in each group pass $H$. Among these, 34/38 with agreement and 12/39 without it are correct for Terra, versus 26/32 and 9/31 for Luna. Of 70 passes with agreement, 43 have multiple survivors and 36 of those are correct. The other 27 have one survivor and 24 are correct. Without agreement, errors rise from 3/9 with two to four survivors to 13/20 with five to nine and 33/41 with ten or more. Before simplification, 9/10 wrong fits with agreement and 36/49 without it pass all extrapolation checks.

\balance
\section{Search and Solver Ablations}
\label{app:ablation}

\paragraph{Rerunning search.}
For each variant in Table~\ref{tab:components} we pair 480 runs, charge reused responses their original time and tokens and keep the last full round on timeout. SA drops by 12.9 pp $[8.8,17.4]$ without text, 11.0 pp $[7.3,15.0]$ for greedy search, 8.5 pp $[5.4,11.8]$ for NMSE and 0.8 pp $[0.0,1.9]$ without agreement. All variants retain $H$ and competitor search. On identical first-round Synth proposals, subset search recovers 51 of 258 equations, greedy selection seven and fitting all terms together one.

\paragraph{Holding outputs fixed.}
In a separate replay, the search stops at its original round and all 259 recoveries remain unchanged. Correct and wrong acceptances rise from 221 and 11 to 249 and 60 without agreement. In-range probes alone give 240 and 26, omitting pruning gives 98 and seven, and omitting $H$ gives 227 and 17.

\paragraph{Fresh seeds and fixed proposals.}
On 12 Transform tasks and three per Synth domain outside development, \method{} recovers 33/48 versus 20/48 for SRHarness. Removing descriptions, transformations or row feedback gives 22, 25 or 32 recoveries. The library solves 5/24 tasks.

\paragraph{Fitting coefficients.}
Table~\ref{tab:solver_ablation} fixes each Synth reference structure or the additive fit with lowest $\rho_J$ per final pool. Weighted and minimax fits take one step from least squares. The full solver passes all 129 references on $J$ but 15 fail $H$. Refitting all additive candidates and repeating selection gives 220 correct and 21 wrong acceptances with least squares and 230 and 15 with weighting.

\begin{table}[!ht]
\caption{Fits passing the numerical checks\\at fixed structure.}
\label{tab:solver_ablation}
\centering
\setlength{\tabcolsep}{2pt}
\begin{tabularx}{\columnwidth}{@{}Lrrr@{}}
\toprule
 & \shortstack{Reference\\(129)} & \multicolumn{2}{c}{\shortstack{Searched\\(480)}} \\
\cmidrule(lr){2-2}\cmidrule(l){3-4}
Fit & $J$ and $H$ & $J$ & $J$ and $H$ \\
\midrule
Least squares & 119 & 175 & 162 \\
Weighted least squares & \textbf{129} & 265 & \textbf{250} \\
Minimax & 21 & 27 & 22 \\
Weighted minimax & 115 & 264 & 209 \\
Full iterative solver & 114 & \textbf{270} & 214 \\
\bottomrule
\end{tabularx}
\end{table}

\begin{figure*}[!t]
\centering
\includegraphics[width=.88\textwidth]{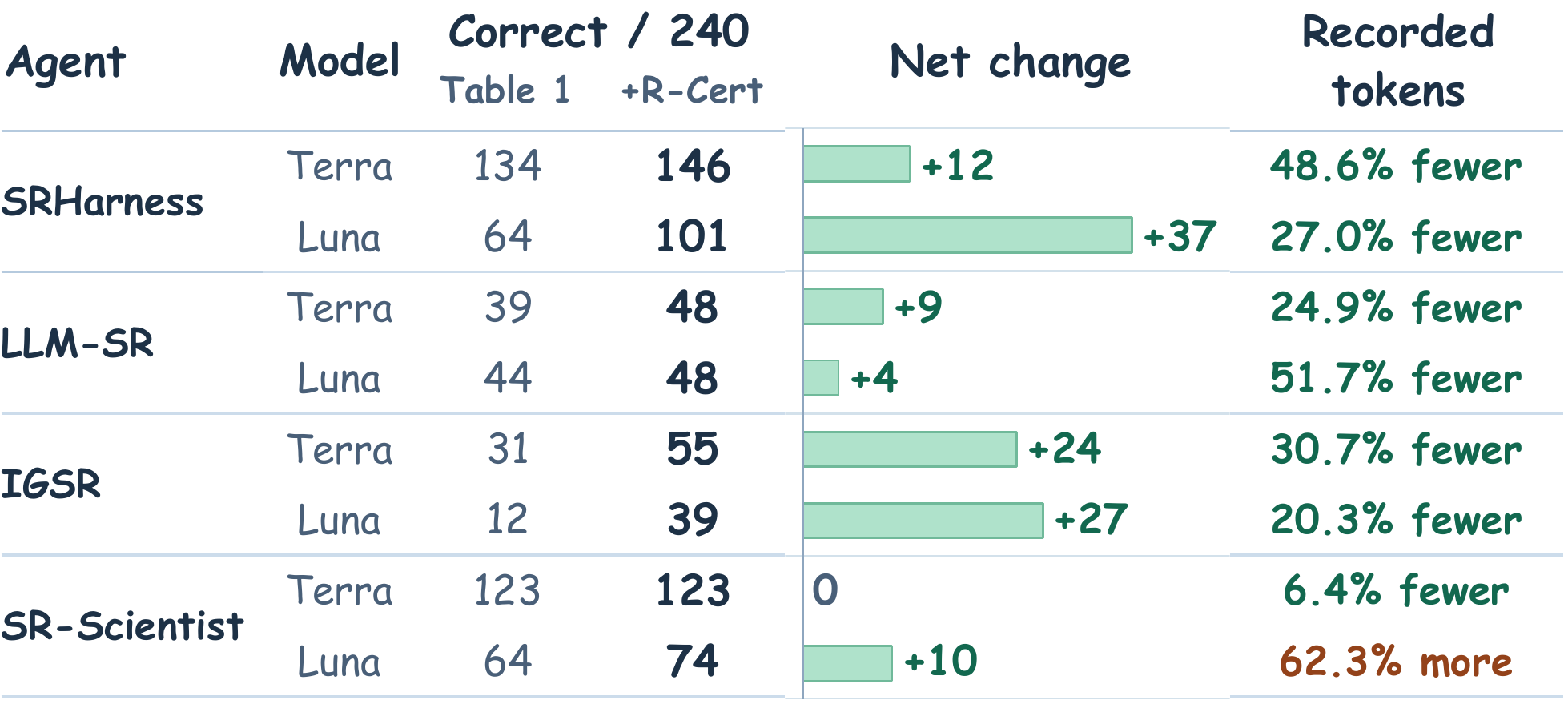}
\caption{Equation recovery and recorded token use with \rcert{} relative to each agent in Table~\ref{tab:standalone}.}
\Description{Relative to Table 1, the systems with R-Cert recover 12 and 37 more equations for SRHarness, 9 and 4 for LLM-SR, 24 and 27 for IGSR, and 0 and 10 for SR-Scientist, with Terra and Luna respectively. Recorded token use is lower in all but the SR-Scientist run with Luna.}
\label{fig:agent_transfer}
\end{figure*}

\paragraph{Refining the chosen equation.}
In a separate replay, we minimize $\sum_i(r_i/\tau_i)^2$ on $J$ with fixed tolerances before locking. Of 177 updates, 171 preserve terms, pass $J$ and agree with all survivors. Keeping these, correct acceptances rise from 221 to 226 and errors from 11 to 12 at unchanged SA.

\section{Stopping and Transfer}
\label{app:transfer}\label{app:time_controls}

\paragraph{Replaying the same search.}
We replay 2,047 ERBench-60 rounds, first changing when to stop and then which equation to select. The three policies in Section~\ref{sec:transfer} accept zero wrong fits with Terra and one, two and one with Luna. Selecting with \rcert{} gives 76 and 31 correct acceptances. Relative to NMSE, \rcert{} raises yield by 26.7 pp $[17.5,36.7]$ with Terra and 15.0 pp $[8.3,22.5]$ with Luna. In 218 of 480 separate 30-round LLM-SRBench runs, SRHarness ranks a numerically correct fit first at some round. The final equation fails that test in 13 runs, six also by symbolic grading.

\newpage
\nobalance
\paragraph{Running \rcert{} on LLM-SRBench.}
Each agent generates its own candidates. \rcert{} reserves 20\% of observations for a single final test. All agents use high reasoning effort, with 1,800\,s per task for LLM-SR and IGSR and 5,400\,s for SRHarness and SR-Scientist. Token totals omit 426 calls with missing usage.

\paragraph{Results by agent and task.}
Transform accounts for 106 of the 123 additional recoveries in Figure~\ref{fig:agent_transfer}. With Terra, SR-Scientist recovers 123 equations in both runs and uses 6.4\% fewer recorded tokens with \rcert{}. With Luna, it recovers ten more equations at a cost of 62.3\% more recorded tokens.

\paragraph{Candidate agreement.}
The four agents check only their own candidates. On Synth, 63 of their 112 acceptances are wrong. \method{} searches for competitors and makes ten errors in 70 acceptances.

\newpage
\section{Testing New Initial States}
\label{app:states}

\paragraph{Simulated observations.}
After search we simulate each reference over the first 10\% of the training span, up to five time units. We scale the initial state by $\kappa$. For oscillators we scale position and add $\kappa-1$ to velocity. Each condition uses 500 \texttt{float32} points from $\kappa=1$ or $1.5$, or 125 each from $\kappa\in\{0.5,0.8,1.2,1.5\}$. Table~\ref{tab:state_passes} covers 67 of 70 accepted Synth fits, excluding two sign violations and one integration failure. \texttt{PO42} is separate and passes $H$ only after refinement.

\begin{table}[H]
\caption{Equations passing all 500\\simulated observations.}
\label{tab:state_passes}
\centering
\renewcommand{\arraystretch}{1.22}
\setlength{\tabcolsep}{2pt}
\begin{tabularx}{\columnwidth}{@{}Lrrrr@{}}
\toprule
& \multicolumn{2}{c}{\shortstack{Original\\coefficients}} & \multicolumn{2}{c}{\shortstack{Refined\\coefficients}} \\
\cmidrule(lr){2-3}\cmidrule(l){4-5}
Initial states & Correct & Wrong & Correct & Wrong \\
\midrule
Training state & 50/57 & 7/10 & 56/57 & 9/10 \\
One new state & 48/57 & 2/10 & 53/57 & 2/10 \\
Four new states & 47/57 & \textbf{0/10} & 54/57 & \textbf{0/10} \\
\bottomrule
\end{tabularx}
\end{table}

\clearpage
\end{document}